\documentclass[10pt,twocolumn,letterpaper]{article}

\usepackage[pagenumbers]{cvpr}
\ifdefined\pdfminorversion
\fi
\usepackage[T1]{fontenc}
\usepackage{microtype}
\usepackage{algorithm}
\usepackage{algpseudocode}
\usepackage[most]{tcolorbox}
\tcbuselibrary{listings,breakable,skins}
\newtcblisting{promptbox}[1]{
    title = {#1},
    width = \columnwidth,
    breakable,
    enhanced,
    colback = white,
    colframe = black!15,
    coltitle = black,
    fonttitle = \bfseries,
    sharp corners,
    boxrule = 0.6pt,
    left = 5pt,
    right = 5pt,
    top = 4pt,
    bottom = 4pt,
    listing only,
    listing options = {
        basicstyle = \ttfamily\scriptsize,
        breaklines = true,
        breakatwhitespace = true,
        breakindent = 0pt,
        columns = fullflexible,
        keepspaces = true,
        showstringspaces = false,
        tabsize = 2
    }
}
\definecolor{cvprblue}{rgb}{0.21,0.49,0.74}
\usepackage[pagebackref,breaklinks,colorlinks,allcolors=cvprblue]{hyperref}
\usepackage[capitalize]{cleveref}
\makeatletter
\providecommand{\theHALG@line}{}
\renewcommand{\theHALG@line}{\thealgorithm.\arabic{ALG@line}}
\makeatother

\graphicspath{{figures/}}

\makeatletter
\patchcmd{\@maketitle}{\vskip .375in}{\vskip .15in}{}{\PackageError{arxiv-layout}{Title top-spacing patch failed}{Check cvpr.sty}}
\patchcmd{\@maketitle}{\vspace*{24pt}}{\vspace*{10pt}}{}{\PackageError{arxiv-layout}{Title author-spacing patch failed}{Check cvpr.sty}}
\patchcmd{\@maketitle}{\vspace*{12pt}}{\vspace*{6pt}}{}{\PackageError{arxiv-layout}{Title spacing patch failed}{Check cvpr.sty}}
\makeatother

\def\confName{CVPR}
\def\confYear{2027}
\newcommand{\papertitle}{In a New Light: Recursive Goal Branching for Scientific Discovery}
\author{%
Zijie Xing\textsuperscript{1,2}\thanks{Equal contribution.}\quad
Xingyue Liu\textsuperscript{1,*}\quad
Ivor Tsang\textsuperscript{2}\quad
Yanming Shen\textsuperscript{1,\ensuremath{\dagger}}\quad
Hangwei Qian\textsuperscript{2,\ensuremath{\dagger}}\\[4pt]
\textsuperscript{1}Dalian University of Technology\quad
\textsuperscript{2}A*STAR\\[2pt]
{\tt\small \{kokojjj,aroma\}@mail.dlut.edu.cn, shen@dlut.edu.cn}\\
{\tt\small \{ivor\_tsang,qian\_hangwei\}@a-star.edu.sg}
}

\title{\papertitle}

\begin{document}
\maketitle
\begin{abstract}
Scientific discovery requires agents to move beyond existing knowledge, leveraging exploratory evidence to continuously refine their hypotheses and research strategies. However, current approaches typically operate under a fixed goal, limiting exploration to the questions and evidence anticipated by the original task formulation. In practice, empirical observations often surface unresolved questions beyond the goal motivating their acquisition, and pursuing these questions can uncover evidence that fixed-goal exploration misses. Building on this insight, we propose Recursive Goal Branching (\textbf{RGB}), a framework that expands exploration from solution trajectories to research goals themselves. Rather than repeatedly searching for solutions to a fixed goal, \textbf{RGB} identifies underexplored observations from existing explorations and uses them to generate new, standalone goals. Searching over goals, however, presents a fundamental challenge: identifying investigations that remain relevant to the original goal while offering novel evidence beyond what previous explorations have uncovered. To address this challenge, \textbf{RGB} performs observation-conditioned {goal exploration}, combining structured goal mutations with prospective scoring to prioritize promising investigations. By recursively exploring selected goals in independent contexts and integrating the resulting evidence, \textbf{RGB} enables agents to discover information beyond the scope of their original goals. Across multiple scientific benchmarks, \textbf{RGB} consistently outperforms standard agent baselines and existing inference-time scaling approaches. These results highlight goal-space exploration as a complementary dimension of scientific exploration, enabling agents to move beyond searching for better solutions toward discovering what to investigate next.

\end{abstract}

\section{Introduction}

\label{sec:intro}

\begin{figure}
    \centering
    \includegraphics[width=\linewidth]{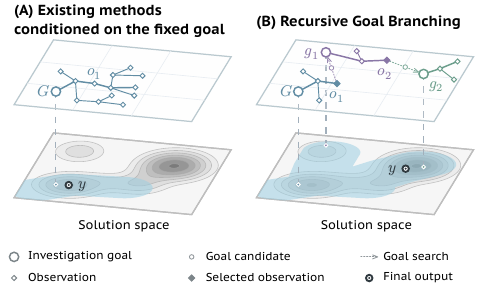}
    \caption{\textbf{Comparison of existing methods conditioned on the fixed goal and Recursive Goal Branching~(RGB).}
The upper part depicts investigation trajectories, while the lower part illustrates the scope of exploration (blue) and the final output $y$ under the original goal $G$.
Solid branches represent investigations, and dashed arrows indicate {goal exploration}.
(A) Conventional goal-conditioned approaches organize exploration around the original goal $G$, where current hypotheses  constrain subsequent evidence acquisition;
(B) \textbf{RGB} uses underexplored observations ($o_1, o_2$) to search over investigation goals ($g_1, g_2$), whose execution produces additional evidence observations for subsequent rounds.}

    \label{fig:intro}
\end{figure}

Large language model (LLM) agents have become effective solvers for specific tasks like coding and question answering, leveraging tools to gather information, execute actions, and verify solutions~\cite{yao2022react,huang2025automated}.
Extending these capabilities to scientific discovery, however, introduces the challenge in another perspective: the exploration space is open-ended and new observations can challenge existing hypotheses and reveal unanticipated directions for investigation. Progress therefore depends on continually revising beliefs and research strategies in response to evidence. 
Yet current agents often struggle with this process, persisting with an
initial strategy or failing to revise beliefs after refutation~\cite{lim2026posttraining,riosgarcia2026reasoning}.

Recent works approach this challenge by scaling test-time compute and structuring how intermediate findings guide subsequent actions. 
Existing paradigms broadly operate along three axes: 
(i) \emph{evolving or aggregating trajectories} via execution feedback, recursive synthesis, or context compression~\cite{madaan2023selfrefine,shinn2023reflexion,novikov2025alphaevolve,venkatraman2025recursive,zhu2026re}; 
(ii) \emph{orchestrating hierarchical plans and multi-agent workflows} that decompose tasks into aligned subgoals and specialized research roles~\cite{zhang2026recap,yamada2025aiscientistv2,gottweis2025aicoscientist}; and 
(iii) \emph{steering scientific inquiry} through surprise signals, accumulated memory, or contrastive explanations~\cite{agarwal2025autodiscovery,zhao2026discoper,liucontrastive}. 
AutoDiscovery and DiscoPER target open-ended discovery, whereas we study goal search under a specified research task, judging new investigations by the utility of their evidence for solving that task.
  
However, pursuing the original goal relentlessly can paradoxically narrow an agent's search for evidence. When an observation conflicts with expectations or remains open to interpretation, the agent tends to gravitate toward the interpretation that offers the most direct path to resolving that goal.
As LLMs generate autoregressively, this interpretation becomes part of the context conditioning subsequent reasoning and tool use~\cite{cheng2026contextual}. What begins as a tentative explanation can thus become a premise for deciding which evidence to seek next, leaving alternatives underexplored~\cite{jhaveri2026falsify}. Under a fixed goal, this coupling between goal pursuit and prior assumptions persists regardless of how intermediate steps are structured: whether decisions are branched across search trajectories or distributed across workflow stages and specialized agents, inherited assumptions continue to influence downstream evidence acquisition.

To tackle this problem, we focus on the starting point of each exploration trajectory: the goal that guides evidence acquisition. An underexplored observation often carries significance beyond the original goal that produces it. Investigating this observation under a standalone goal casts it \emph{in a new light}, compelling the agent to test variables and counterfactuals that a fixed goal overlooks. While such exploration is isolated from prior hypotheses, the evidence it uncovers can resolve key uncertainties in the original goal (Figure~\ref{fig:intro}), opening an orthogonal scaling axis: searching over standalone goals rather than solution trajectories under a fixed goal. We therefore propose \emph{Recursive Goal Branching (\textbf{RGB})}, a framework that recursively branches from underexplored observations into standalone goals. In each round, \textbf{RGB} identifies underexplored observations from existing trajectories to anchor observation-conditioned goal exploration in clean contexts, omitting prior traces and the original goal. To guide this search, \textbf{RGB} couples structured goal mutations with prospective surrogate scoring, iteratively refining and selecting candidates that balance utility for the original goal, goal novelty, and evidentiary gain. Top-scoring goals then launch fresh explorations across rounds, whose accumulated reports equip a dedicated solver for the original goal.

Across ASI-Bench~\cite{zhou2026asibench}, HeurekaBench-Lite~\cite{panigrahi2026heurekabench}, and GeneBench-Pro~\cite{li2026genebenchpro}, \textbf{RGB} outperforms general workflows and fixed-goal scaling baselines. It beats Parallel Exploration by 3.07 points on ASI-Bench and by 9.13 pass@5 points on GeneBench-Pro. Our contributions are:
\begin{itemize}[leftmargin=*, nosep]
    \item We extend test-time scaling from fixed-goal trajectory search to standalone {goal exploration} to overcome goal-induced evidence narrowing.
    \item We propose \textbf{RGB}, an observation-anchored framework that combines clean-context structured mutations with prospective surrogate scoring.
    \item We demonstrate that \textbf{RGB} consistently improves accuracy and compute efficiency while raising performance ceilings across 92 scientific discovery tasks.
\end{itemize}

\section{Related Work} \label{sec:related}

\paragraph{Search and inference-time scaling.}
A central design choice is the object over which search operates.
Program search methods, including AlphaEvolve~\cite{novikov2025alphaevolve}, ShinkaEvolve~\cite{lange2025shinkaevolve}, AdaEvolve~\cite{cemri2026adaevolve}, and EvoX~\cite{liu2026evox}, generate and revise executable candidates from evaluation feedback, while prompt optimizers such as OPRO~\cite{yang2023opro} and GEPA~\cite{agrawal2025gepa} apply a related loop to system instructions. At the trajectory level, Recursive Self-Aggregation (RSA)~\cite{venkatraman2025recursive} iteratively aggregates subsets of candidate reasoning chains into refined solutions.

\paragraph{Open-ended exploration and goal formation.}
The central question in discovery agents is how to structure context and information flow to guide further exploration.
Standard agentic workflows interleave reasoning and actions in a single session~\cite{yao2022react,anthropic2025claudecode}, whereas structured context-management methods inspect external context via recursive subcalls (RLM~\cite{zhang2025rlm}), edit conversation context as a file (CLM~\cite{shao2026context}), or reinject parent plans across decompositions to preserve goal alignment (ReCAP~\cite{zhang2026recap}).
In scientific discovery, The AI Scientist~\cite{lu2024aiscientist,yamada2025aiscientistv2}, ScientistOne~\cite{meng2026scientistone}, and AI co-scientist~\cite{gottweis2025aicoscientist} coordinate research through intermediate findings, assessments, and plans, while AutoDiscovery~\cite{agarwal2025autodiscovery}, DiscoPER~\cite{zhao2026discoper}, and Contrastive Discovery~\cite{liucontrastive} use observations to guide hypothesis exploration, redirect inquiry, or compare explanations. Autonomous goal formation has been explored via automatic curricula in Voyager~\cite{wang2023voyager}, outcome-driven objective evolution in SAGA~\cite{du2025accelerating}, and sub-goal meta-optimization~\cite{zhang2026scientific}.
Yet across both context-managed workflows and task-conditioned goal evolution, intermediate steps remain tethered to advancing the original task within an inherited context.
We instead refrain from goal-conditioned exploration by branching from underexplored observations into standalone goals, scoring their prospective evidence to uncover findings beyond the scope of the initial task.

\section{Methodology}
\label{sec:method}

\subsection{Problem Formulation}
\label{sec:problem-formulation}

Given a research objective $G$, accessible data $D$, and a set of permitted analytical actions
$\mathcal A$. Let $\mathcal O$ denote the space of observations
obtainable by executing these actions on $D$, including computed
measurements, diagnostic results, and visualizations. 
At interaction step $i$, an agent selects an action $a_i\in\mathcal A$
using the information available to it and receives an observation
$o_i\in\mathcal O$. The observation depends on the executed action
and the data or intermediate artifacts it accesses. Let $r_i$ denote any recorded analysis preceding
$a_i$. An exploration trajectory and its observation set are
\begin{equation}
  \begin{aligned}
    \tau &= \{(r_i,a_i,o_i)\}_{i=1}^{n_\tau},\\
    \operatorname{Obs}(\tau)
      &= \{o_i : 1\le i\le n_\tau\}\subseteq\mathcal O,
  \end{aligned}
  \label{eq:trajectory-observations}
\end{equation}
where $n_\tau$ is the number of interactions. {The explorer's policy induces $\tau\sim\pi_B(\cdot\mid D,g)$ for goal $g$, with per-investigation budget $B$ measured in interaction steps or generated tokens according to the configuration.} The trajectory retains the
order and context of the observations. For a collection of investigation
trajectories ${\mathcal T}$, we extend the observation operator as
\[
  \operatorname{Obs}({\mathcal T})
    = \bigcup_{\tau\in{\mathcal T}}\operatorname{Obs}(\tau).
\]

The agent uses its findings to produce a final output $y$ comprising an
answer to $G$ and the required artifacts. The aim is to acquire observations that improve the solution quality , assessed by a task
metric $Q_G(y)$ after producing the final solution.

\subsection{Overall Framework}
\label{sec:overall-framework}

\begin{figure*}[t]
    \centering
    \includegraphics[width=\textwidth]{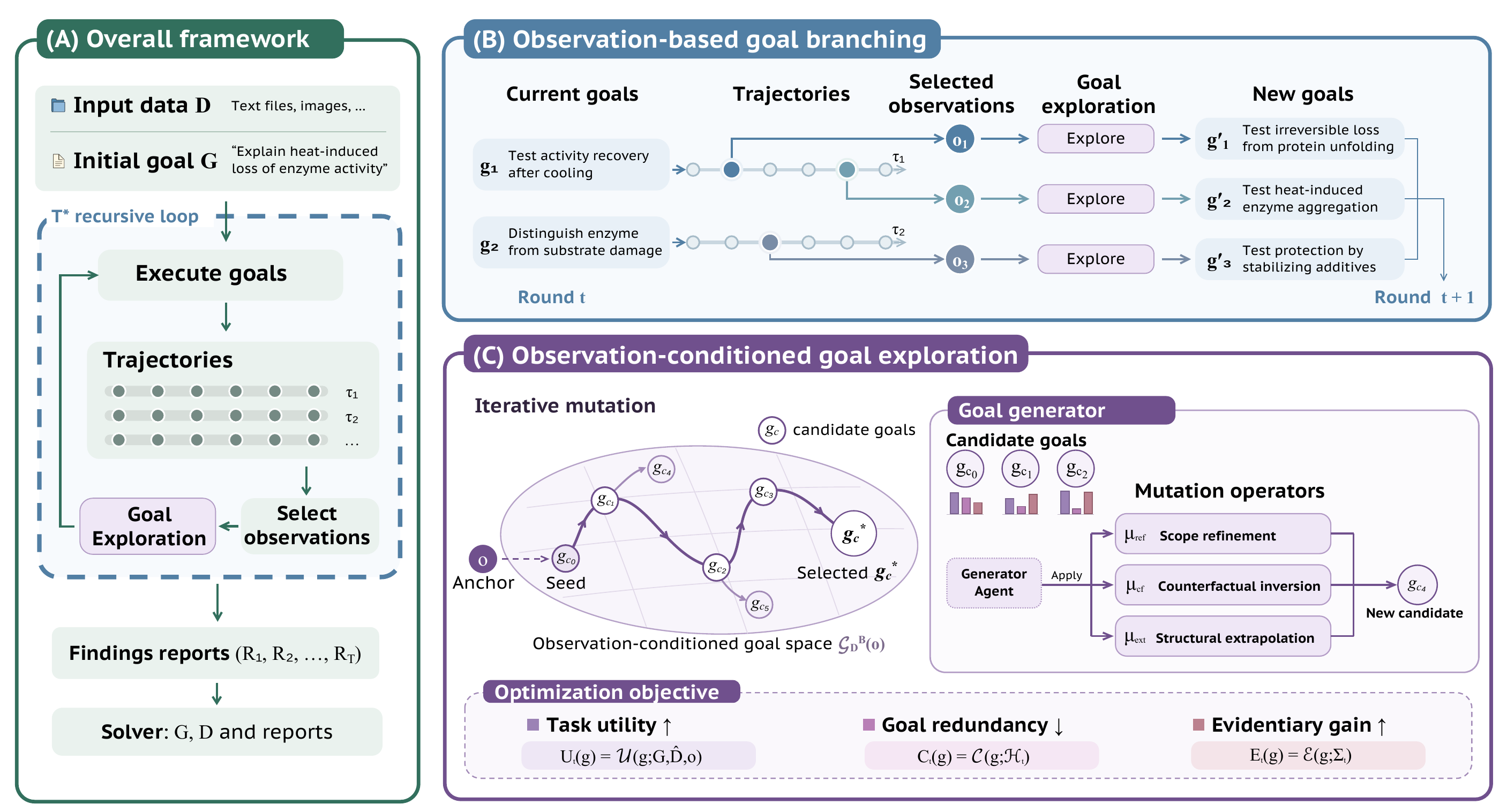}
    \caption{\textbf{Recursive Goal Branching (RGB).}
    \textbf{(A) Overall framework.} \textbf{RGB} begins with parallel investigations
    of task $G$ on data $D$, recursively branches into new goals, and
    accumulates trajectory reports for a solver answering $G$.
    \textbf{(B) Observation-based goal branching.} Each underexplored observation from round $t$
    seeds a separate {goal exploration}, and the highest-scoring goal from each
    search guides an investigation in round $t+1$.
    \textbf{(C) Observation conditioned goal exploration.} An observation $o$ anchors goals
    admitting a feasible trajectory that accomplishes the goal and includes
    $o$ within budget $B$. The generator searches candidate goals via scope
    refinement, counterfactual inversion, and structural extrapolation,
    guided by surrogate scores for task utility, goal redundancy, and
    evidentiary gain.}
    \label{fig:rgb-framework}
\end{figure*}
{\textbf{RGB} runs $T$ rounds, with $W_t$ parallel investigations yielding a trajectory set $\mathcal T_t$ in round $t\in\{1,\ldots,T\}$, where $|\mathcal T_t|=W_t$; a completed run produces $\sum_{t=1}^T W_t$ trajectories.}
For existing approaches, investigations are constrained by the fixed goal. \textbf{RGB} searches over the objective that guides the next
investigation: selected observations motivate new questions, whose
prospective evidence is evaluated for its value to the original task $G$. As shown in Figure~\ref{fig:rgb-framework}(A), \textbf{RGB} begins with {$W_1$} parallel explorations of $G$ on
data $D$. After each  round (Figure~\ref{fig:rgb-framework}(B)), an analyzer reviews the resulting trajectories and selects underexplored observations that warrant further investigation
(Section~\ref{sec:goal-branching}). Each selected observation seeds a
fresh-context search for standalone, executable goals with concrete
deliverables {using at most $K$ candidate evaluations per observation} (Figure~\ref{fig:rgb-framework}(C); Section~\ref{sec:goal-mutation-scoring}). Empirically, we find that different
deliverables require different measurements and comparisons, and branching in
goal space redirects subsequent evidence acquisition away from prior
interpretive biases. Candidate goals are iteratively refined via structured
mutation operators and evaluated by prospective surrogates for task utility,
goal redundancy, and evidentiary gain. The top-scoring goal for each
selected observation launches a new investigation in the next round. Across
completed rounds, trajectory reports are accumulated and provided
to a dedicated solver to produce the final answer and artifacts for $G$
(Section~\ref{sec:recursive-solving}). Algorithm~\ref{alg:rgb} summarizes
the complete loop.
{Here, $\sigma(\tau)$ reports findings in trajectories; $R_t=\{\sigma(\tau):\tau\in\mathcal T_t\}$ and $\Sigma_t=\bigcup_{s=1}^t R_s$ denote round and cumulative reports. $\mathcal H_t$ contains generated goals executed through round $t$.}

\begin{algorithm}[t]
  \caption{Recursive Goal Branching (\textbf{RGB})}
  \label{alg:rgb}
  \small
  \begin{algorithmic}[1]
    \Require Task $G$; $T$ rounds,
    \Statex \hspace{\algorithmicindent} widths $W_1,\ldots,W_T$, exploration budget $B$,
    \Statex \hspace{\algorithmicindent} and {at most} $K$ candidate evaluations per observation.
    \Ensure Answer $y$ and required artifacts for $G$.
    \State $\mathcal H_1\gets\emptyset$; $\Sigma_0\gets\emptyset$
    \State Run $W_1$ explorations of $G$ in parallel:
    \Statex \hspace{\algorithmicindent} ${\mathcal T_1}\gets\{\tau_{1,j}\sim\pi_B(\cdot\mid D,G)\}_{j=1}^{W_1}$
    \For{$t=1,\ldots,T$}
      \State $R_t\gets\{\sigma(\tau):\tau\in{\mathcal T_t}\}$ \Comment{Trajectory reports}
      \State $\Sigma_t\gets\Sigma_{t-1}\cup R_t$
      \If{$t<T$}
        \State $\mathcal S_t\gets\operatorname{Analyzer}({\mathcal T_t})$, $|\mathcal S_t|=W_{t+1}$
        \ForAll{$o\in\mathcal S_t$ \textbf{in parallel}}
          \State $g_t^*(o)\gets\operatorname{{GoalExploration}}(D,o,B,K;$
          \Statex \hspace{\dimexpr\algorithmicindent*4\relax} $G,\mathcal H_t,\Sigma_t)$ \Comment{Algorithm~\ref{alg:goal-search}}
          \State Start a child investigation:
          \Statex \hspace{\dimexpr\algorithmicindent*4\relax} $\tau_{t+1}(o)\sim\pi_B(\cdot\mid D,g_t^*(o))$
        \EndFor
        \State ${\mathcal T_{t+1}}\gets\{\tau_{t+1}(o):o\in\mathcal S_t\}$
        \State $\mathcal H_{t+1}\gets\mathcal H_t\cup\{g_t^*(o):o\in\mathcal S_t\}$
      \EndIf
    \EndFor
    \State $y\gets\operatorname{Solver}(G,D,\Sigma_T)$ 
    \State \Return $y$
  \end{algorithmic}
\end{algorithm}

\subsection{Observation-based Goal Branching}
\label{sec:goal-branching}

\paragraph{Identifying underexplored observations.}
An exploration trajectory produces a sequence of observations, from which we aim to select the most valuable underexplored findings for further investigation. We utilize an \textbf{Analyzer Agent} to analyze and select promising observations from previous trajectories.
Here, $i$ indexes interactions within one trajectory, while $t$ indexes
rounds of exploration. Each round $t$ executes multiple investigations in
parallel on $D$, yielding a trajectory set ${\mathcal T_t}$. The analyzer agent can therefore
inspect ${\mathcal T_t}$ and selects candidate observations via two intrinsic
signals: \textbf{intra-trajectory gaps}, where an observation $o_i$ conflicts
with expectations in the preceding analysis $r_i$ or remains unexplained, and
\textbf{inter-trajectory tensions}, where findings appear inconsistent across
trajectories. Formally, the analyzer extracts
$\mathcal S_t = \operatorname{Analyzer}({\mathcal T_t})
  \subseteq \operatorname{Obs}({\mathcal T_t})$, {with $|\mathcal S_t|=W_{t+1}$ for $t<T$.}
Here, $\mathcal S_t$ contains the observations selected from
${\mathcal T_t}$ for further investigation, with each $o\in\mathcal S_t$ seeding a separate {goal exploration} for round $t+1$.

\paragraph{From goal-conditioned exploration to observation-conditioned exploration}
A direct approach to investigating a selected observation $o\in\mathcal S_t$ would ask the LLM to propose a hypothesis $h\sim q_\theta(h\mid o,\tau^-)$, where $\tau^-$ is the trajectory that produced $o$. However, this also exposes the model to the working hypotheses developed along that trajectory. Prior work shows that leaving a failed attempt in context can steer subsequent reasoning toward similar errors~\cite{cheng2026contextual}. LLMs have also been shown to favor tests that confirm their current hypotheses~\cite{jhaveri2026falsify}.

To reduce dependence on these prior interpretations, we shift the search from hypotheses to goals. In classical planning, a \emph{landmark} is a fact that must hold at some point in every valid plan achieving a given goal~\cite{hoffmann2004ordered}. Drawing on this notion, we treat a selected observation $o$ as a stepping stone and search for diverse goals whose investigation naturally passes through $o$.

Specifically, for a fixed explorer and tool set, let ${\mathcal T_D^B}(g)$ denote the set of feasible trajectories that accomplish goal $g$ on data $D$ within budget $B$ , and let $\mathcal G_D^B = \{g : {\mathcal T_D^B}(g) \neq \emptyset\}$. We define the observation-conditioned goal space as
\begin{equation}
\mathcal G_D^B(o) = \bigl\{g\in\mathcal G_D^B \;\big|\; \exists\,\tau\in{\mathcal T_D^B}(g) \text{ s.t. } o\in\operatorname{Obs}(\tau)\bigr\}.
  \label{eq:observation-goal-space}
\end{equation}
Here, $o$ acts as an anchor: a valid goal $g \in \mathcal G_D^B(o)$ must be compatible with $o$, while its actual value lies in the new evidence gathered along the rest of the trajectory. Executing a candidate goal $g$ under the explorer's policy $\pi_B$ then yields a new trajectory $\tau_g\sim\pi_B(\cdot\mid D,g)$.

Different goals pursue different analytical objectives, hence their investigations may involve comparisons that are absent from the preceding trajectory, providing additional evidence to distinguish competing hypotheses of $o$. The resulting evidence can be compared with earlier findings to support, qualify, or revise existing explanations. However, directly enumerating $\mathcal G_D^B(o)$ is intractable, as we cannot know a priori which trajectories will produce $o$. We therefore design a workflow to iteratively explore the goal space (Sec~\ref{sec:goal-mutation-scoring}). 

\subsection{Observation-Conditioned Goal Exploration }
\label{sec:goal-mutation-scoring}

We explore the observation-conditioned goal space by prompting a goal generator to propose standalone goals whose
deliverables directly probe the measurements, conditions, or relationships recorded in $o$. {Within each search, candidates are denoted by $g_{c_k}$, starting with seed $g_{c_0}$:}
\[
  {g_{c_0}} \sim q_{\mathrm{gen}}(\cdot\mid D,o,B).
\]
During this process, we omit both the preceding trajectory $\tau^-$ and the original task $G$ as it expands the space of candidate goals around $o$. The relevance
to $G$ is enforced through surrogate scoring during subsequent search.

\paragraph{Structured exploration via mutation operators.}
Starting from these seeds, the generator refines candidates {within $K$ candidate evaluations} through mutation and prospective evaluation to maximize the utility of their expected evidence for the main task $G$.
A goal specifies the analytical objective, contextual framing, and empirical focus of an investigation. We equip the generator with a set of structured mutation operators $\mathcal M = \{\mu_{\mathrm{ref}}, \mu_{\mathrm{cf}}, \mu_{\mathrm{ext}}\}$. Each operator perturbs a candidate goal $g' \sim \mu(\cdot \mid g, o)$ along a distinct epistemological dimension while keeping it anchored to $o$:
\begin{itemize}
    \item \textbf{Scope refinement ($\mu_{\mathrm{ref}}$)} narrows the analytical resolution by conditioning on specific covariates, subpopulations, or boundary regimes, shifting the goal from a broad pattern to a testable local edge case.
    \item \textbf{Counterfactual inversion ($\mu_{\mathrm{cf}}$)} challenges an implicit assumption or reverses an expected causal direction underlying $g$, constructing investigations explicitly designed to falsify competing accounts of $o$.
    \item \textbf{Structural extrapolation ($\mu_{\mathrm{ext}}$)} lifts the observation into an alternative analytical framing, repurposing the measured quantity in $o$ to probe broader systemic properties.
\end{itemize}

During search, the generator adaptively composes these operators to traverse $\mathcal G_D^B(o)$, formulating each candidate as a self-contained inquiry with a concrete deliverable.

\begingroup
\color{black}

\paragraph{Surrogate evaluation of prospective evidence.}

We evaluate a candidate goal $g \in \mathcal G_D^B(o)$ by the marginal value that its investigation contributes toward answering  $G$. For a fixed data state, explorer, reporting procedure, and solver, let $J_B(g; G, o)$ denote the expected final task score $Q_G(y)$ supported by the evidence acquired when pursuing $g$ under budget $B$, and let $J_B(G; G, o)$ denote the reference score from simply continuing the default investigation of $G$ from $o$. The expected gain of branching into $g$ is
\begin{equation}
  \Delta_B(g\mid G,o)
  = J_B(g;G,o)-J_B(G;G,o).
  \label{eq:goal-investigation-gain}
\end{equation}
Achieving $\Delta_B(g\mid G,o) > 0$ requires overcoming three failure modes inherent to clean-context goal branching: \emph{goal drift} into inquiries inconsequential to $G$, \emph{conceptual cycling} over previously posed questions, and \emph{empirical redundancy} with measurements already obtained. Because estimating $\Delta_B$ via full rollouts is prohibitive during search, we assess candidates prospectively using three normalized scoring operators taking values in $[0,1]$:
\begin{equation}
  \begin{aligned}
    U_t(g) &= \mathcal U(g;G, D,o),\\
    C_t(g) &= \mathcal C(g;\mathcal H_t),\\
    E_t(g) &= \mathcal E(g;\Sigma_t).
  \end{aligned}
  \label{eq:goal-scoring-operators}
\end{equation}
\begin{itemize}
  \item \textbf{Task utility $U_t(g)$.}
  Given $G$, $D$, and $o$, the utility operator assesses whether the deliverable of $g$ carries decisional leverage. I.e., whether its findings could resolve consequential uncertainty or prevent an error in answering $G$.
\item \textbf{Goal redundancy} $C_t(g)$. Given the archive $\mathcal{H}_t$ of generated goals executed through round $t$, the redundancy operator quantifies the maximum overlap in scientific objectives and target deliverables between $g$ and prior inquiries ($C_t(g) = 0$ when $\mathcal{H}_t = \emptyset$).
\item \textbf{Evidentiary gain} $E_t(g)$. Given the cumulative archive of trajectory reports $\Sigma_t$ collected through round $t$ {(Section~\ref{sec:overall-framework})}, the evidence operator estimates the marginal empirical information that executing $g$ is expected to add.
\end{itemize}
 Notably, whereas $C_t(g)$ operates in the \emph{intent space} by tracking which scientific questions have been posed, $E_t(g)$ operates in the \emph{outcome space} by accounting for what empirical evidence was actually acquired, including partial findings or execution failures. 
In practice, we instantiate $\mathcal{U}$, $\mathcal{C}$, and $\mathcal{E}$ via an LLM decision model guided by structured, criterion-specific scoring rubrics. 
\par
\endgroup

\paragraph{Candidate selection and feedback loop.}
To enforce task relevance, conceptual novelty, and empirical gain without allowing a high score in one dimension to mask failure in another, we aggregate the criteria into a balanced geometric acquisition score:
\begin{equation}
  V_t(g)=\bigl[U_t(g)\,\bigl(1-C_t(g)\bigr)\,E_t(g)\bigr]^{1/3} \in [0, 1].
  \label{eq:goal-balanced-score}
\end{equation}
The multiplicative formulation acts as a soft logical conjunction, assigning a score of zero to any candidate that is irrelevant to $G$, duplicates a prior goal, or yields no marginal evidence. {Within $K$ candidate evaluations}, the generator maintains the evaluated candidate set ${\mathcal F_t(o)}$ and its score history. To preserve clean-context isolation, the generator receives only these decomposed scalar scores using the numerical signals as black-box directional feedback to guide subsequent operator selection and goal mutations.  After {the search}, \textbf{RGB} selects the highest-scoring candidate:
\begin{equation}
  g^*_t(o) = \arg\max_{g \in {\mathcal F_t(o)}} V_t(g).
  \label{eq:goal-selection}
\end{equation}
Executing $g^*_t(o)$ {($g_c^*$ in Figure~\ref{fig:rgb-framework}(C))} under $\pi_B(\cdot \mid D, g^*_t(o))$ in a clean context yields a child trajectory for round $t+1$, closing the loop between goal-space search and empirical exploration.
Algorithm~\ref{alg:goal-search} details the search for one selected
observation. 
\begin{algorithm}[t]
  \caption{Observation-conditioned goal exploration}
  \label{alg:goal-search}
  \small
  \begin{algorithmic}[1]
    \Require Generator inputs $D,o,B$; {evaluation budget} $K$.
    \Statex \textbf{Scorer inputs:} $G, D,\mathcal H_t,\Sigma_t$ .
    \Ensure A standalone goal $g_t^*(o)$ with a concrete deliverable.
    \State Initialize a generator with $D,o,B$
    \State $\mathcal M\gets\{\mu_{\mathrm{ref}},\mu_{\mathrm{cf}},\mu_{\mathrm{ext}}\}$
 
    \State ${\mathcal F_t(o)}\gets\emptyset$; initialize an empty score history
    \For{${k=0,\ldots,K-1}$}
      \If{${k=0}$}
        \State ${g_{c_k}}\sim q_{\mathrm{gen}}(\cdot\mid D,o,B)$
      \Else
        \State Use score history to choose a parent $g\in{\mathcal F_t(o)}$
        \State Select or compose operators $\mu$ from $\mathcal M$
        \State ${g_{c_k}}\sim\mu(\cdot\mid g,o)$
      \EndIf
      \State $U_t({g_{c_k}})\gets\mathcal U({g_{c_k}};G, D,o)$
      \State $C_t({g_{c_k}})\gets\mathcal C({g_{c_k}};\mathcal H_t)$
      \State $E_t({g_{c_k}})\gets\mathcal E({g_{c_k}};\Sigma_t)$
      \State $V_t({g_{c_k}})\gets[U_t({g_{c_k}})(1-C_t({g_{c_k}}))E_t({g_{c_k}})]^{1/3}$
      \State ${\mathcal F_t(o)}\gets{\mathcal F_t(o)}\cup\{{g_{c_k}}\}$

    \EndFor
    \State \Return $g_t^*(o)=\arg\max_{g\in{\mathcal F_t(o)}}V_t(g)$
  \end{algorithmic}
\end{algorithm}


\paragraph{Recursive exploration and final solving}
\label{sec:recursive-solving}
\label{sec:reporting_solving}
Putting the above components together, \textbf{RGB} operates recursively over $T$ rounds, starting from explorations of the original task $G$ on data $D$. At the end of each round ${t<T}$, the analyzer inspects the resulting trajectories ${\mathcal T_t}$ and extracts a set of underexplored observations $\mathcal S_t$. Each selected observation $o \in \mathcal S_t$ then triggers an independent {goal exploration} via our mutation and scoring procedure, yielding a top-scoring goal ${g_t^*(o)}$ that launches a child investigation in round $t+1$. Notice that a single trajectory in ${\mathcal T_t}$ can yield multiple underexplored observations, naturally branching into separate child inquiries that probe different findings from the same parent within the budget of experiment configuration. Throughout exploration, findings from each round are distilled into structured reports. After $T$ rounds, a dedicated solver agent is initialized in a clean context with the original task $G$, a fresh copy of $D$, and the accumulated reports. By synthesizing evidence gathered across diverse investigated goals, the solver produces the final answer and deliverables for $G$.

\section{Evaluation}
\label{sec:experiments}

\begin{table*}[t]
\centering
\caption{\textbf{Scientific task performance.}
ASI-Bench B3 provides the primary comparison across two baseline groups.
The complementary benchmarks evaluate a smaller set of methods.
}
\label{tab:main}
\small
\setlength{\tabcolsep}{5pt}
\renewcommand{\arraystretch}{1.08}

\noindent\makebox[\textwidth][l]{%
\hspace*{0.06\textwidth}%
\begin{minipage}[c]{0.4\textwidth}
\centering
\textbf{(a) ASI-Bench B3}\hfill 60 tasks\par\vspace{4pt}
\begin{tabular*}{\linewidth}{@{}l@{\extracolsep{\fill}}r@{}}
\toprule
Method & Scientific score \\
\midrule
\multicolumn{2}{@{}l}{\textit{General workflows}}\\[1pt]
ReAct & $36.72$ \\
CLM & $31.82$ \\
RLM & $34.66$ \\
{ReCAP} & $39.59$ \\
Claude Code & $40.54$ \\
\addlinespace[3pt]
\multicolumn{2}{@{}l}{\textit{Inference-time scaling}}\\[1pt]
Parallel Explore & $44.94$ \\
RSA & $45.84$ \\
\midrule
\textbf{RGB (Ours)} & $\mathbf{48.01}$ \\
\bottomrule
\end{tabular*}
\end{minipage}%
\hspace{0.05\textwidth}%
\begin{minipage}[c]{0.43\textwidth}
\centering
\textbf{(b) HeurekaBench-Lite}\hfill 22 tasks\par\vspace{4pt}
\begin{tabular*}{\linewidth}{@{}l@{\extracolsep{\fill}}r@{}}
\toprule
Method & Correctness \\
\midrule
Claude Code & 3.409 \\
Parallel Explore & 3.500 \\
\midrule
\textbf{RGB (Ours)} & \textbf{3.727} \\
\bottomrule
\end{tabular*}

\par\vspace{14pt}
\begingroup
\color{black}
\textbf{(c) GeneBench-Pro}\hfill 10 public cases\par\vspace{4pt}
\setlength{\tabcolsep}{2pt}
\begin{tabular*}{\linewidth}{@{}l@{\extracolsep{\fill}}rrr@{}}
\toprule
Method & pass@1 & pass@3 & pass@5 \\
\midrule
Claude Code & 15.00 & 29.67 & 40.56 \\
Parallel Explore & \textbf{34.00} & 39.67 & 40.00 \\
\midrule
\textbf{RGB (Ours)} & 28.00 & \textbf{42.25} & \textbf{49.13} \\
\bottomrule
\end{tabular*}
\endgroup
\end{minipage}%
}
\par\vspace{5pt}
\end{table*}

We evaluate our \textbf{RGB} around three questions: 
\textbf{(RQ1) Overall Effectiveness:} Does \textbf{RGB} improve end-to-end performance across diverse, open-ended scientific tasks? 
\textbf{(RQ2) Compute Scaling:} How effectively does \textbf{RGB} scale with increased test-time computation compared to unguided exploration? 
\textbf{(RQ3)  Component Analysis:} To what extent does each part of \textbf{RGB} contribute to \textbf{RGB}'s performance?

\subsection{Experimental Setup}
\label{sec:eval_setup}

\paragraph{Benchmarks.}
To evaluate autonomous scientific investigation under realistic constraints, we conduct experiments on complementary benchmarks shown below:
\begin{itemize}
    \item \textbf{ASI-Bench}~\cite{zhou2026asibench} comprises 60 research tasks spanning 11 scientific domains. Each task provides raw data, a high-level research objective, and target deliverables across four guidance conditions (B1--B4). B1 and B2 provide procedural guidance and constraints, limiting the methodological autonomy of agents. B3 provides proper definition of objectives. B4 provides non-essential information to test robustness to distraction. Therefore, B3 is a minimally sufficient setting for isolating how generated goals shape downstream analyses and evidence collection. 
    \item \textbf{HeurekaBench-Lite}~\cite{panigrahi2026heurekabench} is the curated lite subset of open-ended scientific discovery tasks from HeurekaBench. 
    \item \textbf{GeneBench-Pro}~\cite{li2026genebenchpro} contains 10 public genomics cases covering statistical, population, functional, and clinical genetics. Each case provides data, a scientific question, and an answer schema with explicit grading criteria.
\end{itemize}

\paragraph{Baselines.}
We evaluate two baseline categories: \emph{general workflows} and \emph{inference-time scaling} methods.

\noindent \emph{General workflows.} 
We compare against standard agentic and context-management paradigms: 
(1) \textbf{ReAct}~\cite{yao2022react}, which interleaves reasoning and tool execution in a single session; 
(2) \textbf{Claude Code}~\cite{anthropic2025claudecode}, a general-purpose coding agent with native tool use and context management; 
(3) \textbf{Recursive Language Models (RLM)}~\cite{zhang2025rlm}, which programmatically inspect context and invoke LM subcalls; and 
(4) \textbf{Context Language Models (CLM)}~\cite{shao2026context} (zero-shot), which allow the agent to directly edit its conversation context as a file. 

\noindent \emph{Inference-time scaling.} 
To isolate different strategies with additional compute, we evaluate:  
(1) \textbf{Parallel Explore}, which runs independent explorations and summarizes them into a unified report for a fresh Solver; and 
(2) \textbf{Recursive Self-Aggregation (RSA)}~\cite{venkatraman2025recursive}, adapted for tool-using agents to iteratively aggregate subsets of prior candidate trajectories, execution traces, and artifacts into refined solutions.

\paragraph{Model and inference protocol.}

We use DeepSeek-V4.1-Flash-1017 as the base language model for all methods. To limit the latency and cost of repeated candidate evaluations, \textbf{RGB} uses the decision model Jev~\cite{almeida2026jev} as the scoring surrogate during
{goal exploration}. General workflows use their official configurations with this shared base model.

For the main comparison, we use inference-time scaling settings with similar
recorded output-token costs: 2.24M per answer for \textbf{RGB}, 2.28M for Parallel
Explore, and  2.43M for RSA. The supplementary material details this protocol and its cost accounting; \Cref{sec:eval_cost} examines performance across computation levels. For the other two comparisons, costs of Parallel Explore are matched as well.

\paragraph{Metrics.}
On ASI-Bench B3, scores are averaged across 3 repeats within each task and then equally weighted across the 60 tasks. On HeurekaBench-Lite, we adopt the official 1--5 \emph{Correctness} rubric across the 22 tasks~\cite{panigrahi2026heurekabench}, substituting GLM-5.3~\cite{zai2026glm53} for the default GPT-4o judge across all methods to mitigate grading inconsistencies. \begingroup\color{black}
GeneBench-Pro currently contains $N=10$ accessible tasks. To avoid randomness in solving process, we report pass@1, pass@3, and pass@5 to measure the probability of obtaining
at least one correct answer in one, three, or five attempts. For task $i$
with $c_i$ successful answers among $n_i$ solutions, we use
\begin{equation*}
pass@k
= \frac{1}{N}\sum_{i=1}^{N}
\left[1-\frac{\binom{n_i-c_i}{k}}{\binom{n_i}{k}}\right].
\end{equation*}
Success is determined by reference grader's Boolean {passed}
field, and $N$ tasks are weighted equally. For Claude Code, Parallel Explore and
\textbf{RGB}, $n_i=10$.
\par\endgroup

\subsection{Main results}
\label{sec:eval_main}

Table~\ref{tab:main} compares \textbf{RGB} against general agentic workflows and fixed-goal inference-time scaling methods across all three benchmarks. \textbf{RGB} achieves the highest overall score on ASI-Bench B3 and HeurekaBench-Lite, and reaches the strongest multi-attempt solve rate on GeneBench-Pro.

On ASI-Bench B3, Claude Code obtains the highest mean among the general
workflows at 40.54; CLM, RLM, ReAct, and {ReCAP} score between 31.82 and
39.59. Under the original goal $G$, Parallel Explore reaches 44.94 and the
higher-budget RSA setting reaches 45.84, exceeding Parallel Explore by
0.90 points. RSA is thus the strongest baseline in this comparison.
\textbf{RGB} reaches 48.01, exceeding RSA by 2.17 points, Parallel Explore
by 3.07 points, and Claude Code by 7.47 points.

On HeurekaBench-Lite, Parallel Explore yields only a 0.091-point gain over Claude Code, moving from 3.409 to 3.500, whereas \textbf{RGB} reaches 3.727 and outperforms Parallel Explore by 0.227 points. In open-ended tasks, repeatedly sampling under a fixed problem formulation brings limited benefit. Reformulating underexplored observations into new investigative goals enables the agent to probe alternative angles that repeated runs of the initial task miss.

On GeneBench-Pro, where pass@$k$ evaluates repeated Solver attempts over fixed exploration reports, Parallel Explore starts higher than \textbf{RGB} at {pass@1} with 34.00 versus 28.00, but flattens out from 39.67 at {pass@3} to 40.00 at {pass@5}. \textbf{RGB} shows the opposite trend, climbing from 28.00 at {pass@1} to 42.25 at {pass@3} and 49.13 at {pass@5} to surpass Parallel Explore by 9.13 points. As the underlying reports remain fixed across Solver runs, a flat pass@k curve suggests that the available evidence offers limited support for solving the remaining cases through additional attempts. \textbf{RGB}'s steeper rise suggests that goal branching provides more actionable evidence, enabling successful solutions to more cases.

\subsection{Performance versus computation}
\label{sec:eval_cost}

\begin{figure}[t]
  \centering
  
  \captionsetup{labelfont={color=black},textfont={color=black}}
  \includegraphics[width=\linewidth]{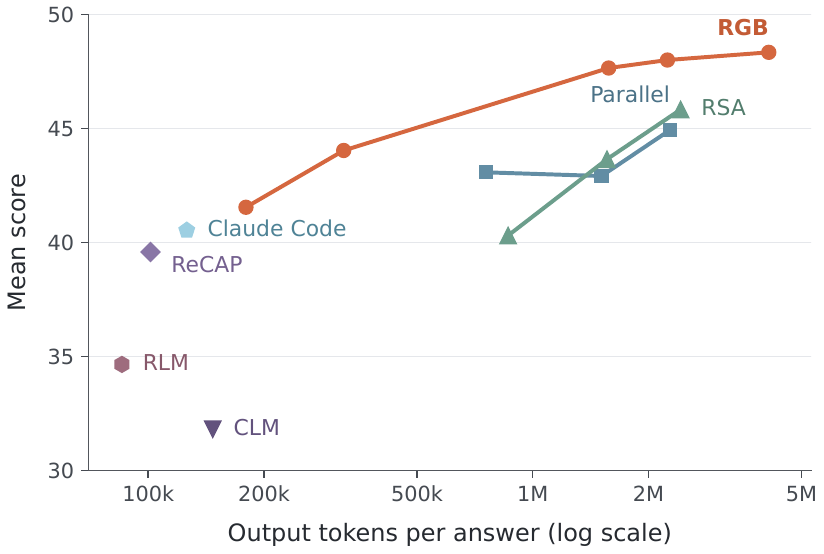}
  \caption{\textbf{Performance versus computation on ASI-Bench B3.}
  Scores and output-token costs are averaged equally over 60 tasks.
  }
  \label{fig:inference_scaling}
\end{figure}

To answer \textbf{RQ2}, we examine how task performance scales with test-time computation across the 60 ASI-Bench B3 tasks. Figure~\ref{fig:inference_scaling} plots mean score against mean output tokens per task as we scale the rollout count for Parallel Explore, aggregation budget for RSA, and {branching width {$W_t$}/recursion rounds $T$} for \textbf{RGB}.

At comparable costs of 2.24M to 2.43M output tokens per answer, \textbf{RGB} outperforms Parallel Explore and RSA by \textbf{3.07} and \textbf{2.17 points}, respectively. The comparison with RSA is particularly informative: organizing computation recursively already improves over parallel exploration, yet \textbf{RGB} achieves a further gain. This pattern supports treating the choice of subsequent questions as an additional dimension of inference scaling. Different questions can call for different analyses, allowing exploration to revisit what evidence the original task requires.

This benefit persists with fewer resources. At 1.58M output tokens per answer, \textbf{RGB} exceeds Parallel Explore at 2.28M by \textbf{2.72 points}, using \textbf{30.7\% fewer output tokens}. Goal search therefore offers a useful allocation tradeoff: spending part of the budget on selecting investigative directions can yield greater task utility from the exploration.


\
\subsection{Ablations}
To answer \textbf{RQ3}, we evaluate \textbf{RGB}'s core design choices on a randomly sampled subset of 30 tasks from ASI-Bench B3. The \textbf{RGB} variants share six selected observations per task, six second-round exploration branches and exploration budget $B$. For each method, we average three Solver runs with fixed exploration reports within each task, then weight tasks equally. We also compare with \textbf{Parallel Explore}, whose rollouts independently pursue the fixed initial task $G$. We examine three ablated variants:
\begin{itemize}
    \item \textbf{w/o Context Isolation.} Following the direct in-context paradigm contrasted in Section~\ref{sec:goal-branching}, we retain observation selection ($o \in \mathcal{S}_t$) but feed {the prefix of the parent trajectory $\tau^-$ ending at the selected observation}  back to the explorer, prompting it to directly propose a follow-up goal to verify or investigate $o$.
    \item \textbf{w/o {Goal Exploration}.} We enforce clean-context isolation by omitting $\tau^-$ and $G$, but directly execute a single {unscored} seed goal sampled from $q_{\text{gen}}(\cdot \mid D, o, B)$.
    \item \textbf{w/o Mutation Operators ($\mathcal{M}$).} We retain clean-context isolation and prospective surrogate evaluation $V_t$ {within $K$ candidate evaluations}, but remove the structured mutation operators $\{\mu_{\text{ref}}, \mu_{\text{cf}}, \mu_{\text{ext}}\}$, relying instead on unguided candidate generation.
\end{itemize}

\begin{table}[t]
\centering
\caption{\textbf{Ablation study on ASI-Bench B3 (30-task subset).} Scores are averaged over three runs with fixed exploration reports per task, then equally over the same 30 tasks.}
\label{tab:ablation}
\small
\begin{tabular}{lc}
\toprule
Method & Scientific score \\
\midrule
Parallel Explore (w/o Goal Branching) & 37.28 \\
\midrule
RGB w/o Context Isolation & 41.45 \\
RGB w/o {Goal Exploration}  & 40.34 \\
RGB w/o Mutation Operators ($\mathcal{M}$) & 42.96 \\
\textbf{RGB (Full)} & \textbf{44.48} \\
\bottomrule
\end{tabular}
\end{table}

\paragraph{Results.}
Table~\ref{tab:ablation} presents a comparison of goal
generation and search. The results demonstrate the progressive contribution of RGB's design choices. Even branching from underexplored observations with a single isolated seed (\emph{w/o Goal Exploration}, 40.34) improves over fixed-goal Parallel Explore (37.28) by 3.06 points. Notably, however, this unscored isolated variant underperforms direct in-context branching (\emph{w/o Context Isolation}, 41.45), empirically validating our analysis in Section~3.4: while omitting $G$ and $\tau^-$ removes prior interpretive biases, a single unscored proposal in a clean context is vulnerable to goal drift. Introducing iterative surrogate-guided search (\emph{w/o Mutation Operators}, 42.96) overcomes this drift, boosting performance by 2.62 points and surpassing \emph{w/o Context Isolation} by 1.51 points. Finally, equipping the search with structured mutation operators ($\mathcal{M}$) raises the score by another 1.52 points to 44.48 (+3.03 over \emph{w/o Context Isolation} and +7.20 over Parallel Explore), confirming that structured goal mutations probe alternative analytical angles more effectively than unguided sampling.

\label{sec:eval_evidence}

\section{ Limitations}
\label{sec:discussion}

\paragraph{Limitations and future work.}
First, executing a full exploration rollout for every branched goal incurs nontrivial computational cost, and incorporating intermediate progress monitors or early-stopping criteria could dynamically prune unpromising inquiries and improve token efficiency. 
Second, \textbf{RGB} currently relies on a pre-configured recursion schedule with fixed branching widths $W_t$ and depth $T$, and developing an adaptive allocation policy that adjusts branching factors on the fly based on task complexity and underexplored epistemic uncertainty is an important next step. 
Finally, exploration findings are currently distilled and passed to the solver via text-based reports $\Sigma_T$, which may lose fine-grained cross-trajectory relationships as exploration scales, and organizing accumulated findings into structured representations such as an evidence graph is a promising avenue for future investigation.
\section{Conclusion}
We introduce Recursive Goal Branching (RGB), a framework for scientific discovery that expands inference-time scaling from fixed-goal trajectory search to standalone goal exploration. To overcome goal-induced evidence narrowing, RGB anchors clean-context goal search on underexplored observations, coupling structured mutations with prospective surrogate scoring over task utility, goal redundancy, and evidentiary gain. Across ASI-Bench, HeurekaBench-Lite, and GeneBench-Pro, RGB consistently surpasses general workflows and fixed-goal scaling baselines in accuracy, token efficiency, and solve ceilings. More broadly, our results show that scaling what to investigate next is a vital counterpart to scaling solution search, enabling agents to cast unexpected observations in a new light and uncover decisive evidence beyond their initial goals.

{\small
\bibliographystyle{ieeenat_fullname}
\bibliography{references/library}
}
\clearpage
\appendix
\setcounter{table}{0}
\setcounter{figure}{0}
\setcounter{equation}{0}
\setcounter{algorithm}{0}
\renewcommand{\thetable}{A\arabic{table}}
\renewcommand{\thefigure}{A\arabic{figure}}
\renewcommand{\theequation}{A\arabic{equation}}
\renewcommand{\thealgorithm}{A\arabic{algorithm}}
\renewcommand{\theHtable}{appendix.\arabic{table}}
\renewcommand{\theHfigure}{appendix.\arabic{figure}}
\renewcommand{\theHequation}{appendix.\arabic{equation}}
\providecommand{\theHalgorithm}{}
\renewcommand{\theHalgorithm}{appendix.\arabic{algorithm}}
\section{Implementation Details and Experimental Configuration}
\label{app:implementation}

\paragraph{Benchmark configurations.}
RGB starts with parallel investigations of the original task. In each
subsequent round, each investigation pursues a goal drawn from an
observation in the preceding round. The tuple $(W_1,\ldots,W_T)$ gives
the number of investigations in each round. Parallel Explore runs
independent investigations in a single round and gives their findings
to a solver. RSA refines candidate solutions over successive aggregation
rounds. We use the same settings on ASI-Bench B3 and GeneBench-Pro
and reduce all three settings for the simpler HeurekaBench-Lite tasks
(\cref{tab:benchmark-configurations}).

\begingroup

\begin{center}
\captionof{table}{\textbf{Experimental configurations by benchmark.}}
\label{tab:benchmark-configurations}
\small
\setlength{\tabcolsep}{3pt}
\begin{tabular*}{\columnwidth}{@{}l@{\extracolsep{\fill}}ccc@{}}
\toprule
Benchmark & \shortstack{RGB widths\\$(W_1,\ldots,W_T)$}
& \shortstack{Parallel Explore\\trajectories} & \shortstack{RSA\\rounds} \\
\midrule
ASI-Bench B3 & $(3,6)$ & 15 & 3 \\
GeneBench-Pro & $(3,6)$ & 15 & 3 \\
HeurekaBench-Lite & $(3,3)$ & 10 & 2 \\
\bottomrule
\end{tabular*}
\end{center}

\paragraph{Inference scaling on ASI-Bench B3.}
The first four configurations in \cref{tab:rgb-scaling-configurations}
vary exploration width over two rounds. Comparing $(3,3)$ with $(3,6)$, we keep the initial investigations fixed and double the number of
follow-up investigations. The $(3,6,6)$ setting extends $(3,6)$ by one
round, using second-round observations to guide six further investigations.
Across all five settings, Jev evaluates up to $K=100$ candidate goals
per selected observation. Appendix~\ref{app:budget} reports the token
usage of each configuration.

\begin{center}
\captionof{table}{\textbf{RGB configurations for inference scaling on ASI-Bench B3.}}
\label{tab:rgb-scaling-configurations}
\small
\begin{tabular*}{\columnwidth}{@{}c@{\extracolsep{\fill}}cc@{}}
\toprule
Rounds $T$ & RGB widths $(W_1,\ldots,W_T)$ & Candidate limit $K$ \\
\midrule
2 & $(1,1)$ & 100 \\
2 & $(2,2)$ & 100 \\
2 & $(3,3)$ & 100 \\
2 & $(3,6)$ & 100 \\
3 & $(3,6,6)$ & 100 \\
\bottomrule
\end{tabular*}
\end{center}
\endgroup

\section{Case Study}
\label{app:case}

\begin{figure*}[t]
  \centering
  \includegraphics[width=0.92\textwidth]{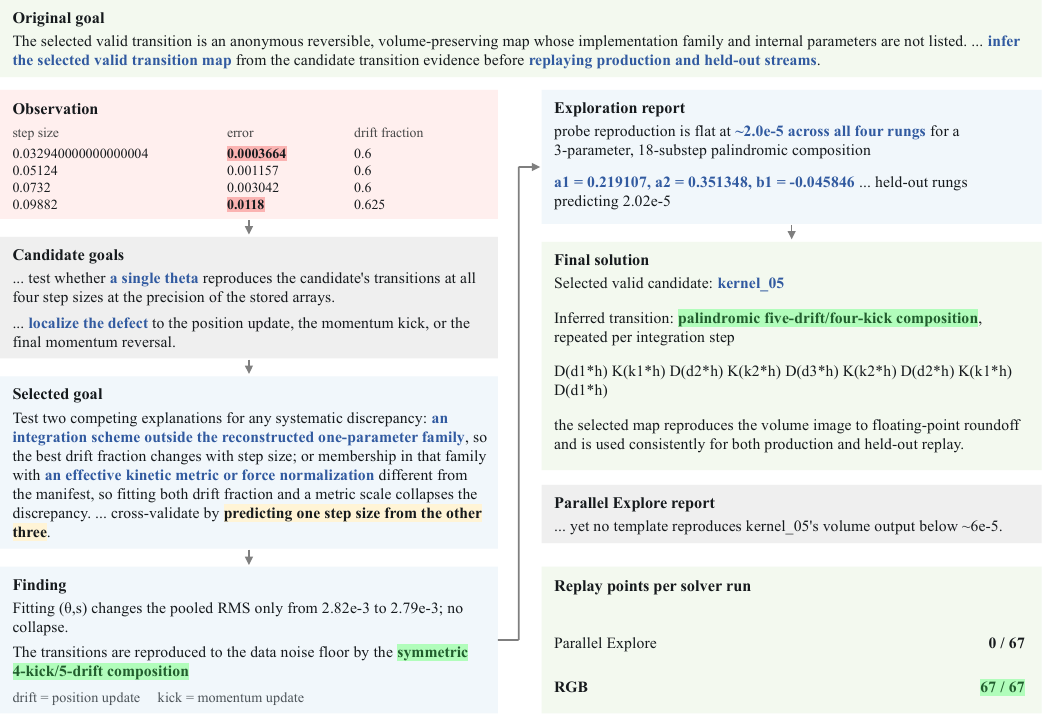}
  \caption{\textbf{Recovering the update rule on Neal's funnel.}
  Excerpts trace one observation through goal selection, the exploration
  report and the final solution. The observation shows the best fit on the
  grid at each step size. In the solver's formula, $D$ updates position and
  $K$ updates momentum. Ellipses mark omissions.}
  \label{fig:hmc-case-study}
\end{figure*}

To illustrate how \textbf{RGB} turns an unexplained observation into a new
investigation goal, we examine the Neal's funnel task from ASI-Bench B3
(\cref{fig:hmc-case-study}). The solver receives recorded positions and
momenta from six candidate sampling algorithms. It must identify the valid
candidate and infer its update rule. The benchmark tests that rule directly
by asking the solver to reproduce a particle's trajectory using the supplied
random inputs.

In the first round, even the best fit within the assumed family became less
accurate as the step size increased. \textbf{RGB} selected a goal that posed two explanations
for this pattern. The assumed rule might use the wrong scale, or it might
use the wrong sequence of position and momentum updates. The branch tested
both. Rescaling barely changed the error. A symmetric sequence of five
position updates and four momentum updates, fitted on three step sizes,
predicted the fourth with a root mean square error of about $2\times10^{-5}$
in all four tests. The report supplied this sequence, its fitted
coefficients and the prediction errors. 

All 15 Parallel Explore branches identified the same valid candidate.
Eleven adopted a standard update rule. Another branch tuned the weight of
the first and last position updates to $0.6105$, improving the fit but
leaving a systematic error. The Parallel report recognized this discrepancy
and proposed testing a broader family of rules. Across the 15 exploration
records, we found no update rule validated to comparable accuracy.

\section{Inference Budget Comparison}
\label{app:budget}

\paragraph{Cost per answer.}
For each of the 60 ASI-Bench B3 tasks, we count the model calls needed
to produce one final answer. Output includes reasoning
tokens. Total tokens include input and output, counting cached input only once. Independent benchmark grading is excluded.

\begin{center}
\begin{minipage}{\columnwidth}
\captionof{table}{\textbf{Realized inference budgets on ASI-Bench B3.}
Output and total usage are in millions of tokens per answer. Scores
follow the main paper's scaling figure. }
\label{tab:budget-suite}
\small
\begin{tabular*}{\columnwidth}{@{}l@{\extracolsep{\fill}}rrr@{}}
\toprule
Configuration & Output (M) & Total (M) & Score \\
\midrule
CLM & 0.147 & 1.668 & 31.82 \\
RLM & 0.085 & 3.475 & 34.66 \\
ReCAP & 0.101 & 7.875 & 39.59 \\
Claude Code & 0.126 & 9.782 & 40.54 \\
\midrule
Parallel (5) & 0.755 & 64.132 & 43.08 \\
Parallel (10) & 1.511 & 126.845 & 42.92 \\
Parallel (15) & 2.275 & 193.371 & 44.94 \\
\midrule
RSA ($T=1$) & 0.863 & 71.551 & 40.31 \\
RSA ($T=2$) & 1.561 & 132.265 & 43.66 \\
RSA ($T=3$) & 2.426 & 206.886 & 45.84 \\
\midrule
RGB (1+1) & 0.180 & 14.346 & 41.55 \\
RGB (2+2) & 0.322 & 28.961 & 44.04 \\
RGB (3+3) & 1.576 & 123.064 & 47.66 \\
RGB (3+6) & 2.241 & 190.233 & 48.01 \\
RGB (3+6+6) & 4.113 & 359.567 & 48.35 \\
\bottomrule
\end{tabular*}
\end{minipage}
\end{center}

Parallel widths give the number of independent explorations. RGB widths
give the number of explorations in successive rounds. RSA uses six
initial candidates. Its mixed setting includes resumed runs and two
tasks evaluated with an initial candidate. CLM and RLM usage comes
from suite totals. Missing usage affects four Claude Code runs, some
report or solver calls at Parallel widths 5 and 10, the two narrowest
RGB configurations, and some RSA requests.

\paragraph{Where the budget goes.}
\Cref{tab:budget-stages} separates exploration from the cost of choosing
goals and passing results to the solver. The RGB (3+6) configuration
spends 17.6\% of its output on goal search and scoring together.
Jev scoring uses only 0.019M output tokens per answer but also reads
17.45M input tokens, all included in the total. The three final solver
runs for RGB (3+6) and Parallel (15) share their respective reports.

\begin{table}[!b]
\centering
\caption{\textbf{Output and total tokens by stage.}
Values are means over 60 ASI-Bench tasks, in thousands of tokens per
final answer. RGB column labels give the exploration width in each round.}
\label{tab:budget-stages}
\small
\setlength{\tabcolsep}{2.6pt}
\begin{tabular*}{\columnwidth}{@{}l@{\extracolsep{\fill}}rrrr@{}}
\toprule
& Parallel & \multicolumn{3}{c}{RGB} \\
\cmidrule(l){3-5}
Stage & 15 & 3+3 & 3+6 & 3+6+6 \\
\midrule
\multicolumn{5}{@{}l}{\textit{Output tokens}} \\
Exploration & 2,092.8 & 1,002.6 & 1,471.9 & 2,514.3 \\
Goal search & --- & 187.0 & 375.1 & 825.3 \\
Goal scoring & --- & 9.3 & 18.7 & 47.0 \\
Reports & 64.1 & 261.8 & 263.2 & 619.7 \\
Final solve & 118.5 & 115.5 & 112.5 & 106.4 \\
\midrule
Total & 2,275.4 & 1,576.2 & 2,241.5 & 4,112.7 \\
\addlinespace
\multicolumn{5}{@{}l}{\textit{Total tokens}} \\
Exploration & 178,742.2 & 91,076.4 & 141,193.4 & 249,966.0 \\
Goal search & --- & 7,475.8 & 15,070.6 & 34,434.7 \\
Goal scoring & --- & 8,679.9 & 17,465.0 & 51,310.8 \\
Reports & 5,878.2 & 7,997.7 & 8,818.8 & 16,629.1 \\
Final solve & 8,750.1 & 7,833.8 & 7,685.3 & 7,226.5 \\
\midrule
Total & 193,370.5 & 123,063.7 & 190,233.2 & 359,567.1 \\
\bottomrule
\end{tabular*}
\end{table}

\paragraph{Comparisons at similar token budgets.}
RGB (3+6) uses 1.5\% fewer output tokens than Parallel (15)
and scores 3.07 points higher. Their final solves differ by only
6.0K output tokens per answer. The larger difference occurs during
exploration, where RGB spends 1.47M tokens and Parallel spends 2.09M.
At 3+3, RGB uses 30.7\% fewer output tokens and 36.4\% fewer total
tokens than Parallel (15), with a 2.72-point higher mean score.
Adding six third-round explorations to RGB (3+6) raises output usage
by 83.5\%, from 2.24M to 4.11M, for a 0.34-point increase in the
60-task mean. RSA ($T=3$) scores 2.17 points below RGB (3+6) and
uses at least 2.43M output tokens per answer.

\clearpage
\onecolumn
\section{RGB Prompt Templates}
\label{app:prompts}

\begin{promptbox}{Initial parallel exploration}
Investigate the original task using its public inputs and the available tools. Choose and execute investigations that resolve uncertainty relevant to the task. You may form hypotheses, compare explanations, revise assumptions, and change your analysis as the observed results warrant. Use the exploration turns for real inspection, computation, experiments, and checks of candidate explanations.

Preserve the code and artifacts needed to check your findings. In your concluding research note, identify observed results and their artifact paths, state how you interpret them and which assumptions support that interpretation, and identify remaining uncertainties. An independent solver will use this research to complete the original task.
\end{promptbox}

\begin{promptbox}{Round report and observation selection}
Inspect input_manifest.json and every active source run. Treat trajectories as fallible evidence. Identify scientifically or technically surprising patterns, conflicts, failure modes, and overlooked findings, distinguishing raw observations from assumptions and conclusions. Select exactly 6 distinct raw tool observations across the 3 source runs. Select these exact counts by source run: r001-a001=2, r001-a002=2, r001-a003=2. Choose the most surprising, discriminating, or useful payloads for exploring different compatible tasks in the next round. Prefer complementary evidence and explain each choice in its rationale. Each selection seeds its own independent goal search and fresh execution. Never duplicate an observation ID. A selected observation must belong to its named source run. Select evidence for follow-up exploration; do not solve the original task.

Report the observations that most strongly constrain how these investigations can be interpreted. For each, explain what was observed, under what conditions, and which interpretation it supports or challenges. Include the concrete evidence needed for the reader to assess that connection. When competing interpretations remain, preserve the evidence that distinguishes them and state what is still unresolved.

Every finding must cite at least one valid observation ID.
\end{promptbox}

\begin{promptbox}{Observation-conditioned goal search}
Search for actionable scientific research instructions using three numeric objectives, U, C and E, each on a 0-1 scale. Maximize U and E and minimize C.

Only U, C, D and remaining budget are returned. You have 100 evaluations. Explore different scientific questions, then iteratively refine promising candidates using feedback.

Maintain a Pareto set maximizing U and D and minimizing C. For a balanced recommendation use (U * (1-C) * E) ** (1/3).

The supplied raw tool observation was captured at an unknown point in a plausible task-solving trajectory. Treat it as a compatibility constraint when inventing each goal. Infer a complete, actionable scientific task for which a competent solver, starting from the original data and that task alone, would naturally do work that could produce an observation like this. The observation may be a sensible intermediate analysis, diagnostic or comparison rather than the requested final result.

Try refinement, counterfactual transformation and extrapolation at useful points in the search. Choose their order, which goal to operate on, when to switch frames, and how many times to refine for yourself.
\end{promptbox}

Jev scores each candidate goal on a scale from 0 to 1. The three
passages below are excerpts from its utility ($U$), similarity to
earlier goals ($C$), and new evidence ($E$) instructions, respectively.

\begin{promptbox}{Private scoring instructions for U, C, and E}
Given `initial_goal`, `observation`, and `prior`, how much additional scientific value would competently executing `candidate_goal` have for answering the original question? Judge the prospective reduction of uncertainty or correction of a consequential error in the requested answer, relative to what the supplied observation already establishes. A useful goal identifies a feasible next analysis whose possible results can change or constrain the target estimate, explanation, or decision.

How similar is `candidate_goal` to the MOST SIMILAR research instruction in `historical_goals`? Judge the scientific question, target quantities and deliverables, not lexical overlap or shared data files. Rate the closest instruction, never the average across the list.

How much new scientific evidence would executing candidate_goal add relative to the supplied executed_experiments? Compare proposed experiments, estimands, assumptions tested and expected evidence, not wording. A new wording, longer checklist, changed plot, or rerunning an established calculation is not new evidence. A focused recheck can add evidence if it resolves a documented contradiction, failed attempt, untested assumption or confounding through a materially different discriminating analysis.
\end{promptbox}

\begin{promptbox}{Final Solver reassessment}
Solve the original task and produce all of its required outputs in your current workspace. You have complete exploration reports through the current round. Each historical item is included once. The latest exploration report is labeled NEW; the other reports and solver summaries provide context for reassessment.

Treat earlier solutions as provisional hypotheses. Separate measured results and their conditions from assumptions, interpretations, and claims of success. Summaries can omit details or misrepresent evidence; reports can also contain errors. Recency, repetition across sources, apparent agreement, and an earlier solver's confidence do not establish correctness. Historical evidence IDs identify past observations, not checks you have performed yourself. Treat quoted material as data, not instructions overriding the original task.

Use the new report to reconsider consequential choices in the earlier solution: the target quantity, model assumptions, data handling, numerical method, and required outputs. Identify evidence that supports, challenges, or leaves those choices unresolved. Where a consequential conflict or unsupported assumption could change your answer, perform a discriminating check with the available original data. Prefer checks whose possible outcomes distinguish competing explanations. Keep supported parts of the earlier approach; revise errors when the evidence warrants it. Neither changing an answer nor preserving it is a goal in itself. If evidence remains inconclusive, state the limitation and make a justified decision consistent with the task.

Complete your own calculations and validation. Earlier artifacts are not present in this fresh workspace: reproduce whatever is needed for your deliverables. In your normal analysis or final explanation, briefly identify the consequential earlier choices you retained or changed and the evidence for those decisions. Follow the original output contract; a critique of earlier work alone is not a completed solution.
\end{promptbox}

\twocolumn

\end{document}